\documentclass{article}
\PassOptionsToPackage{numbers,sort&compress}{natbib}
\usepackage[preprint]{neurips_2025}
\usepackage[T1]{fontenc}
\usepackage{amsmath,amssymb,microtype,booktabs,graphicx,xcolor,pgfplots}
\pgfplotsset{compat=1.18}
\definecolor{blue}{HTML}{225DA0}
\definecolor{teal}{HTML}{006C62}
\definecolor{orange}{HTML}{A64213}
\usepackage[colorlinks=true,linkcolor=blue,citecolor=blue,urlcolor=blue]{hyperref}
\newcommand{\topic}[1]{\par\noindent\textbf{#1.}\enspace}
\newcommand{\repo}{https://github.com/TheClassicTechno/VisionGuard-AI-for-Safer-Driving}
\title{VisionGuard: Can Model Agreement Identify\\ Reliable Driving-Video Answers?}
\author{Juli Huang$^{1}$ \quad Jay Yeung$^{2}$ \quad Timothy F. Gao$^{2}$ \quad Tejiri Aror$^{3}$\\
$^{1}$Stanford University \qquad $^{2}$University of California, Berkeley\\
$^{3}$Georgia Institute of Technology\\
\href{mailto:julih@stanford.edu}{\texttt{julih@stanford.edu}} \quad
\href{\repo}{Code and predictions} \quad
\href{https://huggingface.co/datasets/MCG-NJU/ODV-Bench}{ODV-Bench}}
\hypersetup{pdftitle={VisionGuard: Can Model Agreement Identify Reliable Driving-Video Answers?},pdfauthor={Juli Huang, Jay Yeung, Timothy F. Gao, Tejiri Aror}}
\begin{document}
\maketitle
\begin{abstract}
A driving-video system can seek a second opinion or ask the same model again with reordered choices. Which strategy helps identify errors? A vote can change an answer and also determine whether to return it, making the source of any improvement difficult to isolate. We separate these decisions on 100 ODV-Bench videos using two Qwen3-VL checkpoints and SmolVLM2. A strict single-letter parser rejected every SmolVLM2 reply. Allowing punctuation and matching option text yielded a majority on 55 questions. The vote matched 38 references, one more than Qwen3-VL-4B on those questions. We then held the 4B answers fixed and ranked them for acceptance. At 70\% coverage, expected error was 30.6\% for cross-model agreement, 23.7\% for stability across four choice orders and 26.3\% for agreement combined with support across reordered choices. These pilot estimates depend on parsing and ties. The 4B model also matched 65 references with eight ordered frames and 64 with the last frame alone. These controls leave temporal reasoning unresolved. We release predictions and evaluation code.
\end{abstract}

\section{Introduction}
A driver approaching a junction needs to know which signal applies to the intended maneuver. If several models report a green light, their agreement might encourage a system to pass the answer along. The models could also have selected the same wrong signal. Figure~\ref{fig:case} shows one such failure in our pilot.
\begin{figure}[!b]
\centering
\begin{tikzpicture}[every node/.style={align=center}]
\node[fill=blue!7,text width=5.8cm,minimum height=1.15cm] (a) at (0,0) {\textbf{Three matching predictions}\\Green for straight traffic};
\node[fill=orange!9,text width=5.8cm,minimum height=1.15cm] (b) at (6.6,0) {\textbf{ODV-Bench reference}\\Red for straight traffic};
\node[text=blue] at (0,-.9) {4B kept this answer in all four orders.};
\node[text=orange] at (6.6,-.9) {Unanimity would accept the error.};
\end{tikzpicture}
\caption{A shared error on a traffic signal (pilot ID \texttt{05e8289b8b10f95d}). With normalized parsing, all three checkpoints chose the same option. Rotating the choices also failed to expose the error. Labels paraphrase the options.}
\label{fig:case}
\end{figure}

At TreeHacks in February 2025, our experiences with icy roads and busy intersections led us to build VisionGuard, a prototype for answering questions about driving videos~\citep{project}. Our original voting script returned a single letter for each row. It gave no indication when three answers differed, and even placeholder rows looked unanimous. Appendix~\ref{sec:archive} reconstructs that failure.

We ask whether additional votes are more useful for \emph{revising} a proposed answer or for \emph{selecting} a subset of answers to return. These questions require different comparisons. To measure revision, we compare a voted answer with the original prediction on the same accepted items. To measure selection, we hold each prediction fixed and vary how we rank it for acceptance.

The distinction matters even when a system never revises a single answer. Rejecting hard questions can increase accuracy among the remaining ones. A policy that answers half the questions may then look stronger than a policy that answers nearly all of them. We compare ranking rules at the same number of returned answers and report the full risk curve over their common range.

\begin{itemize}
\item \textbf{Voting on matched questions.} We isolate the effect of replacing an answer and show how the treatment of truncated replies changes the direction of the estimated gain.
\item \textbf{Selection at fixed coverage.} We compare support across models with consistency across choice orders. We quantify how much tied scores alone can change the observed error rate.
\item \textbf{Visual controls.} We compare ordered frames, the last frame, shuffled frames and text alone. We track changes in individual answers that cancel in aggregate accuracy.
\end{itemize}

\section{Related work}
\topic{What can the images establish?}
StreamForest introduces ODV-Bench to test online understanding of driving scenes~\citep{stream}. DriveBench measures how driving models respond to degraded or missing visual inputs~\citep{drive}. We ask what happens to shared errors when two models see the same intervention. TempCompass pairs videos with similar static content but different temporal properties~\citep{tempcompass}. Our controls instead preserve the last image while removing or shuffling earlier frames. This lets us compare replies to the same question, but cannot establish that the original answer requires motion cues.

\topic{When is a repeated answer informative?}
Reordering multiple-choice options can change a language model's answer~\citep{order}. Zheng et al.~\citep{pride} estimate and correct preferences for particular option identifiers. We retain those preferences and measure whether the model still selects the same maneuver when its letter changes. Self-consistency aggregates answers across sampled reasoning paths~\citep{consistency}. We vary the displayed order under greedy decoding and compare two uses of repetition. We compare replacing the first answer by majority vote with retaining it and using repetition to decide when to answer.

\topic{Which questions should a model answer?}
SelectiveNet jointly trains prediction and rejection~\citep{select}. In visual question answering, Whitehead et al.~\citep{whitehead} compare confidence scores with learned selectors, and Dancette et al.~\citep{peers} train a selector using predictions from peer models. We use only decoded replies at inference time. This lets us compare cross-model support and within-model stability without fitting a selector. Traub et al.~\citep{traub} show that the choice of summary metric affects selective classification evaluation. We fix the candidate answers and coverage, average over tied scores and show the range of errors that arbitrary tie breaking permits.

\topic{Scope of the comparison}
Our original prototype filled every row, including ties. The present evaluation separates corrections from gains due to declining questions. For example, a four-order vote can raise the fraction correct among returned answers while losing two matches on precisely those questions (Section~\ref{sec:rq1}). The studies above use different tasks, inputs or training regimes. We make no performance claim against their published systems.

\section{Task and data}
\topic{Prediction task}
Each item consists of a video window $X$, a question $q$, four candidate texts $(c_0,\ldots,c_3)$ and a reference index $t$. A model sees the window, question and candidates in a specified order. We decode the reply to a candidate index, an explicit abstention or an invalid response. Overall accuracy counts both kinds of missing answer as errors. Selective risk counts errors only among returned answers.
\topic{From the benchmark to the pilot} We use the \href{https://huggingface.co/datasets/MCG-NJU/ODV-Bench/tree/5dcf37ccf7c24ac978db2b8aaad471c0b1b66f21}{ODV-Bench release} associated with StreamForest~\citep{stream}. Its 6,348 questions refer to 1,190 video files. We restricted the analysis to the 3,876 four-choice items so that four rotations could balance every answer position. We excluded 14 queries whose end time exceeded the measured stream duration by more than one millisecond. This left 3,862 items from 1,179 videos.

\begin{table}[!ht]
\centering
\caption{Local allocation by task group. We sampled one question per distinct video. Only the pilot contributes to the measurements.}
\label{tab:data}
\begin{tabular*}{\linewidth}{@{\extracolsep{\fill}}lrrr@{}}
\toprule
Video group & Pilot & Validation reserve & Test reserve\\
\midrule
Dynamic object recognition & 30 & 30 & 80\\
Traffic scene retrieval & 30 & 30 & 100\\
Traffic risk analysis & 40 & 40 & 220\\
\midrule
Total & 100 & 100 & 400\\
\bottomrule
\end{tabular*}
\end{table}

Within each group we sorted eligible paths by a fixed hash and selected one eligible row per path by hashing row indices. We excluded duplicate file digests across the allocation in Table~\ref{tab:data}. Identical files cannot cross splits, although different files may depict overlapping scenes. The chosen task proportions define our target sample. They do not estimate the prevalence of hazards on public roads.

We use the publisher's answer key without independent adjudication. Each reference appears exactly once among the four candidates. This check establishes a unique mapping from text to label. It cannot establish that a question is unambiguous or that a person could answer it from eight sampled frames. We use \emph{correct} to mean a match to the original published answer.

\section{Evaluation protocol}
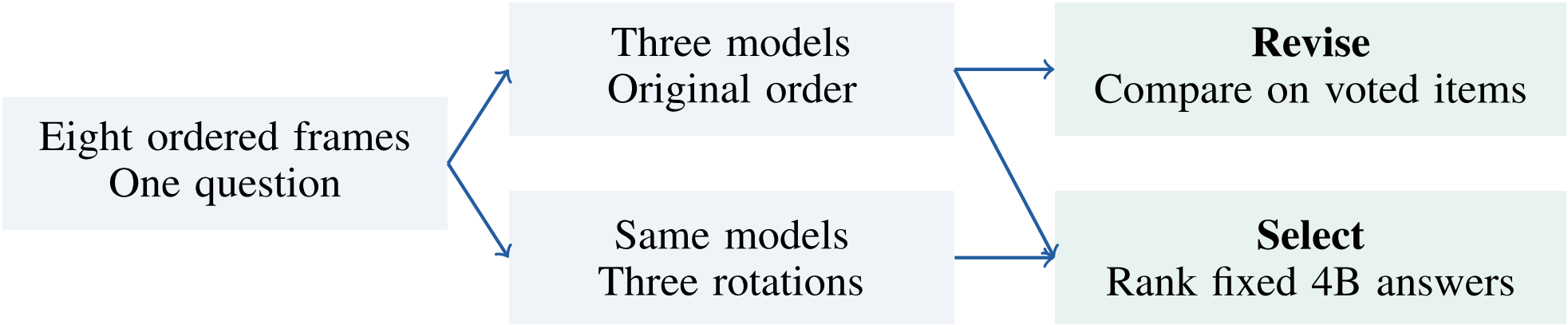
\begin{figure}[!ht]
\centering
\begin{tikzpicture}[box/.style={align=center,minimum height=1.1cm,fill=blue!7,text width=3.45cm},line/.style={->,thick,blue}]
\node[box] (i) at (0,0) {Eight ordered frames\\One question};
\node[box] (v) at (4.2,.78) {Three models\\Original order};
\node[box] (r) at (4.2,-.78) {Same models\\Three rotations};
\node[box,fill=teal!9,text width=4cm] (a) at (9,.78) {\textbf{Revise}\\Compare on voted items};
\node[box,fill=teal!9,text width=4cm] (b) at (9,-.78) {\textbf{Select}\\Rank fixed 4B answers};
\draw[line] (i.east) -- (v.west);
\draw[line] (i.east) -- (r.west);
\draw[line] (v.east) -- (a.west);
\draw[line] (v.east) -- (b.west);
\draw[line] (r.east) -- (b.west);
\end{tikzpicture}
\caption{Two uses of the 12 calls per video. We map letters back to candidate identities before counting votes. The revision comparison uses only original-order calls. Each selection score uses a specified subset of the calls.}
\label{fig:flow}
\end{figure}

\topic{Two decisions}
Figure~\ref{fig:flow} shows how the same calls support two comparisons. In the first, the models can overrule one another. In the second, a vote can only affect the rank of a fixed answer.
\subsection{Votes and acceptance}
Let $v_{mj}$ be the candidate selected by model $m$ under cyclic left shift $j\in\{0,1,2,3\}$, after mapping its letter back to the original candidate. We record missing votes for abstentions and invalid replies. On the original order a majority requires two matching valid votes. Unanimity requires all three. For a separate fallback rule, we retain 4B's original response if no majority exists.

We distinguish a vote that \emph{changes} an answer from a score that helps decide \emph{when to answer}. For the latter, let $y$ be the original 4B answer. We exclude questions without a valid $y$ from the ranking but keep them in the coverage denominator. We measure support for $y$ using
\begin{align}
 A &= \tfrac{1}{3}\sum_m \mathbf{1}\{v_{m0}=y\},&
 P &= \tfrac{1}{9}\sum_m\sum_{j=1}^{3}\mathbf{1}\{v_{mj}=y\},\label{eq:scores}\\
 S &= \tfrac{1}{3}\sum_{j=1}^{3}\mathbf{1}\{v_{\mathrm{4B},j}=y\},&
 C &= (A+P)/2.\nonumber
\end{align}
Here $A$ measures original-order agreement, $P$ measures support across the other orders, $S$ measures 4B's own stability and $C$ gives the two sources of support equal weight. An invalid reply or abstention adds no support. We keep denominators fixed. We use these scores to rank answers. We do not interpret them as probabilities.

\subsection{Risk at a fixed number of answers}
For $k$ accepted questions, coverage is $k/100$ and selective risk is the number of incorrect accepted answers divided by $k$. The \href{\repo/blob/main/research/mac/ensemble/PROTOCOL.md}{pilot protocol} specifies a target of 70 answers. A vote requiring two matching answers could not reach that target. We therefore report the voting rule's actual coverage separately from the fixed-candidate rankings.

If a score tie spans the cutoff, we compute the expected error count under uniform selection within that block. For $e$ errors above the block and $w$ errors among its $b$ items, accepting $r$ from the block gives expected risk $(e+rw/b)/k$. Appendix~\ref{sec:run} details tie bounds, resampling and paired tests.

\topic{Mapping choices back to meaning}
For a left shift $j$, a displayed position $i$ represents original candidate $(i+j)\bmod 4$. For example, a reply of B at shift zero and A at shift one identifies the same candidate. We count that pair as stable. These four orders balance positions but cover only four of the 24 permutations.

\section{Experimental setup}
We ran Qwen3-VL-2B-Instruct and Qwen3-VL-4B-Instruct~\citep{qwen} and the MLX conversion of SmolVLM2-500M-Video-Instruct~\citep{smol}. We abbreviate them as 2B, 4B and Smol. The Qwen models share a family, so their votes cannot be treated as independent replications. We used the 4B answer as the candidate for selection because it performed better in the earlier pilot. This choice used pilot results and makes the ranking comparison exploratory.

We sampled eight distinct frames at evenly spaced indices, rounded to integers, from presentation timestamps in $[\mathrm{start},\mathrm{end})$. We resized frames to 512 pixels wide, rounding the proportional height to a multiple of 32 with a minimum of 128 pixels. We verified identical input bytes before model-specific preprocessing. The models saw ordered stills without explicit timestamps or audio. Smol processed each image without tiling. Its internal preprocessing differs from Qwen's.

Every request contained the original question, four labeled candidates and the instruction \textit{Reply with one letter or UNKNOWN if the evidence is insufficient.} Appendix~\ref{sec:groups} breaks down performance by task. We used greedy decoding, an eight-token output limit and the same user text across models. Native chat templates differed. Appendix~\ref{sec:run} gives the model settings and separates the original-precision and quantized runs.

\topic{Inference and uncertainty}
We used an Apple M5 with 24 GB of unified memory and 8-bit language weights. We fixed the seed at 2025 and the temperature at zero. Our paired bootstrap resamples videos 10,000 times, keeping the four orders together. We report percentile intervals for differences and use exact McNemar tests for paired binary outcomes. Appendix~\ref{sec:run} gives the prompt, revisions, timing and test corrections.

\section{Results}
\subsection{RQ1. Does model size change accuracy and stability?}\label{sec:rq1}
\topic{The larger checkpoint matched more references}
Table~\ref{tab:orders} compares the Qwen checkpoints under strict scoring. The original-order difference was 36 percentage points (95\% paired bootstrap interval 25 to 47). On 40 videos only 4B was correct, on four only 2B was correct, on 25 both were correct and on 31 neither was correct. The two-sided exact McNemar $p$-value was $1.71\times10^{-8}$. Averaging over rotations reduced the difference to 32 points (95\% interval 23.8 to 40.3).

\begin{table}[!ht]
\centering
\caption{Correct responses out of 100 for each option order. The last two columns pool 400 calls per model. Bold marks the higher match count. Strict scoring requires a single letter.}
\label{tab:orders}
\begin{tabular*}{\linewidth}{@{\extracolsep{\fill}}lrrrrrr@{}}
\toprule
Model & Original & Shift 1 & Shift 2 & Shift 3 & UNKNOWN & Invalid\\
\midrule
2B &29&32&31&26&95&8\\
4B &\textbf{65}&\textbf{59}&\textbf{63}&\textbf{59}&21&9\\
\bottomrule
\end{tabular*}
\end{table}

On 58 videos both models returned a valid choice in all four orders. The semantic answer changed at least once on 40 of these for 2B and 26 for 4B. Conditioning on eight valid replies can select easier questions. Across all 100 videos, 4B returned the same valid answer on every rotation for 53 videos. Ten of those answers were wrong.

Requiring three of four matching 4B votes produced 54 correct answers on 74 accepted videos. The original answer was correct on 56 of the same 74 (75.7\%). The apparent gain from 65\% overall to 73.0\% among accepted answers reflects selection. Revising answers by vote cost two matches on that subset.

\subsection{RQ2. How much does frame order matter?}
We kept the original option order and varied visual input. Table~\ref{tab:visual} compares the controls. The shuffled condition permuted the first seven images using the same item-specific permutation for both models. It kept the final frame fixed. The last-only condition removed the preceding seven frames. Text-only requests contained no images or image placeholders.

\begin{table}[!ht]
\centering
\caption{Matches to the original reference and explicit abstentions per 100 videos. Intervals describe ordered minus control in percentage points. Shuffling can change what a viewer could infer from the input.}
\label{tab:visual}
\begin{tabular*}{\linewidth}{@{\extracolsep{\fill}}lrrrrrr@{}}
\toprule
&\multicolumn{3}{c}{2B}&\multicolumn{3}{c}{4B}\\
\cmidrule(lr){2-4}\cmidrule(l){5-7}
Input & Matches & Abstain & 95\% CI & Matches & Abstain & 95\% CI\\
\midrule
Ordered &29&25& &65&6&\\
Last only &28&36&$[-7,8]$&64&7&$[-6,8]$\\
Shuffled &26&23&$[0,7]$&63&9&$[-2,6]$\\
Text only &10&56&$[11,27]$&13&68&$[42,62]$\\
\bottomrule
\end{tabular*}
\end{table}

\topic{Similar totals hide changed answers} The 4B model changed its answer on 13 of 88 jointly valid last-frame comparisons, even though the net difference was one match. Seven items were correct only with ordered frames and six only with the final frame. Removing all images had a larger effect, partly because 4B abstained 68 times. On the 30 questions with valid answers in both conditions, ordered frames matched 24 references and text alone matched 13. These controls leave open whether the models used motion information.

\subsection{RQ3. Can a majority correct the stronger model?}
\topic{The parser determines who can vote}
The instruction asked for one letter. All 400 Smol replies failed that strict test. Some included a period after the letter. Others repeated an option and reached the output limit. A system that silently discards these replies effectively runs a two-model experiment. We report the failure and two sensitivity checks in Table~\ref{tab:parse}.

\topic{Normalized scoring}
After inspecting early replies, we also accepted a letter followed by a period, closing parenthesis or colon, optionally followed by whitespace and the matching option text. We folded case, collapsed whitespace and stripped trailing punctuation from option text. A reply naming an incompatible maneuver remained invalid. This rule recovered 200 of Smol's 400 replies across rotations, including 49 on the original order. It also recovered eight 2B replies and nine 4B replies.

\topic{Prefix sensitivity}
Smol reached eight generated tokens on 227 calls. We additionally accepted a capped reply if the nonempty fragment after the letter matched the beginning of the selected option. This recovered 187 more Smol replies. Several choices can share a prefix, so this check measures the effect of accepting a displayed letter with partial justification. It cannot verify what a longer response would have said.

\begin{table}[!ht]
\centering
\caption{Original-order votes across 100 items. Fractions give correct over accepted. The 4B column counts original 4B matches on the majority's accepted set. The oracle counts items where any model matched the key. A dash means no item qualified.}
\label{tab:parse}
\begin{tabular*}{\linewidth}{@{\extracolsep{\fill}}lrrrrr@{}}
\toprule
Parser & Smol & Majority & 4B on same set & Unanimous & Oracle\\
\midrule
Strict & --- & 25/36 & 25 & --- & 69\\
Normalized & 18/49 & 38/55 & 37 & 2/5 & 73\\
Prefix & 29/94 & 45/66 & 46 & 5/9 & 74\\
\bottomrule
\end{tabular*}
\end{table}

\topic{One correction can reverse the apparent gain}
Under normalized scoring, the majority corrected one 4B error and spoiled no correct answers. On that video the reference described a speed-limit sign seen three seconds earlier. The 4B model chose a turn restriction, while 2B and Smol selected the speed limit. On another item both smaller models selected a lane change instead of the reference answer of a stopped vehicle. They overrode a different wrong 4B response without correcting it.

If we return the 4B answer whenever a majority is unavailable, normalized scoring gives 66 matches in 100 questions, compared with 65 for 4B alone. Under the prefix rule, one rescue and two losses give 64. The direction of this single-item difference depends on parsing. In contrast, an oracle with access to the reference could find a correct member on 73 normalized items. This gap measures available complementary answers, not an attainable gain from voting.

\topic{Shared errors}
The normalized ensemble agreed unanimously on five items and missed three. Two mistakes involved traffic lights and one involved a road sign. The three-way count is too small to estimate a population failure rate. Even so, these examples identify errors that unanimity alone cannot screen out.

\subsection{RQ4. Which answers should the system retain?}
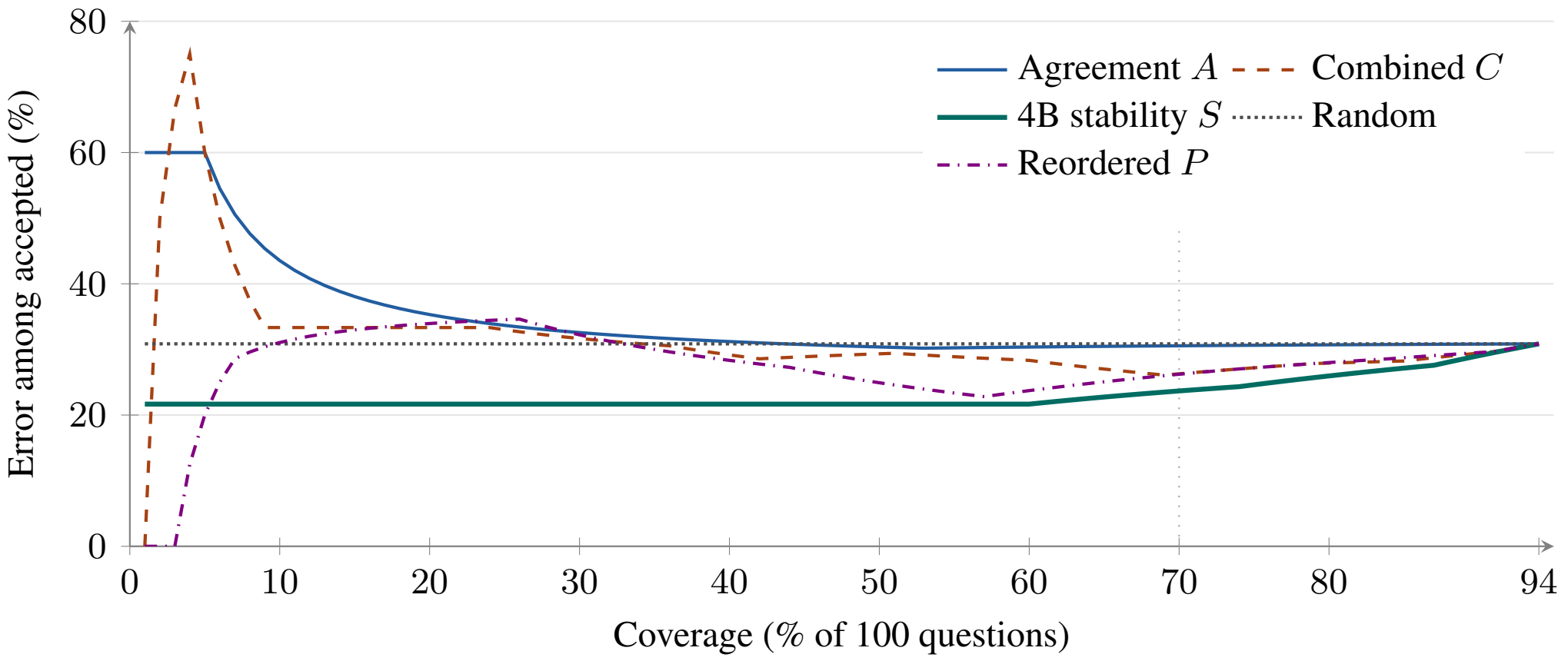
\begin{figure}[!ht]
\centering
\begin{tikzpicture}
\begin{axis}[width=0.99\linewidth,height=6.1cm,xmin=0,xmax=95,ymin=0,ymax=80,
xlabel={Coverage (\% of 100 questions)},ylabel={Error among accepted (\%)},
xtick={0,10,20,30,40,50,60,70,80,94},ytick={0,20,40,60,80},
axis lines=left,axis line style={gray},tick label style={font=\small},label style={font=\small},
ymajorgrids,grid style={black!10},legend style={font=\small,draw=none,at={(0.98,0.97)},anchor=north east,legend columns=2},legend cell align=left]
\draw[black!35,dotted] (axis cs:70,0)--(axis cs:70,48);
\addplot[blue,thick,no marks] table[x=coverage,y=agreement]{risk.dat};
\addlegendentry{Agreement $A$}
\addplot[orange,thick,dashed,no marks] table[x=coverage,y=combined]{risk.dat};
\addlegendentry{Combined $C$}
\addplot[teal,very thick,no marks] table[x=coverage,y=stability]{risk.dat};
\addlegendentry{4B stability $S$}
\addplot[black!70,densely dotted,thick,no marks] table[x=coverage,y=random]{risk.dat};
\addlegendentry{Random}
\addplot[violet,dashdotted,thick,no marks] table[x=coverage,y=rotations]{risk.dat};
\addlegendentry{Reordered $P$}
\end{axis}
\end{tikzpicture}
\caption{Expected selective risk under uniform tie breaking. At 70\% coverage, 4B stability yields 23.7\% risk versus 30.6\% for original agreement. The early spike in agreement risk comes from three errors among five unanimous answers. The curves meet at 94\% coverage because all methods then retain the same answers.}
\label{fig:risk}
\end{figure}

\topic{Ranking permits higher coverage} The normalized majority answered 55 questions. To reach 70\% coverage, each ranking selects 70 of the same 94 valid original 4B answers without changing them. Figure~\ref{fig:risk} shows the full range of feasible coverage.

\begin{table}[!ht]
\centering
\caption{Expected error rates for fixed 4B answers under normalized scoring. Bold and underlined entries mark the lowest and next lowest risk per column. The range spans all choices within the score block tied at 70 answers. Mean risk averages the expected curve from 1 to 94 accepted answers. Calls count model requests per video, including the original 4B request.}
\label{tab:risk}
\begin{tabular*}{\linewidth}{@{\extracolsep{\fill}}lrrrr@{}}
\toprule
Ranking & Calls & Risk at 70\% & Tie range & Mean risk\\
\midrule
Random selection &1&30.9\%&7.1--41.4\%&30.9\%\\
Original agreement $A$ &3&30.6\%&22.9--41.4\%&34.3\%\\
4B stability $S$ &4&\textbf{23.7\%}&20.0--25.7\%&\textbf{23.1\%}\\
Reordered support $P$ &10&\underline{26.2\%}&22.9--28.6\%&\underline{27.4\%}\\
Combined $C$ &12&26.3\%&25.7--27.1\%&31.3\%\\
\bottomrule
\end{tabular*}
\end{table}

\topic{Parsing affects the comparison} At 70\% coverage the combined score reduced expected risk by 4.3 points relative to original agreement (95\% paired interval for $C-A$, $-7.4$ to $-0.2$). The prefix check gives $-4.0$ points with an interval of $-7.8$ to $+1.0$. The conclusion depends on which replies can vote.

Table~\ref{tab:risk} shows the lowest observed risk for 4B stability. Combining scores used three times as many calls for 2.6 points higher risk (95\% interval $-2.1$ to $+9.0$).

\topic{Stability versus agreement}
At 70\% coverage, stability minus agreement was $-6.9$ points (paired 95\% interval $-12.6$ to $-1.4$). Accepting capped prefixes narrowed the gap to $-5.3$ points ($-11.4$ to $+0.7$). The latter interval includes zero.

\section{Discussion}
\topic{Agreement and stability fail in different ways}
Under normalized scoring, the 4B model answered 94 questions. Of these, 41 received support from neither other model, 48 received support from one and five received support from both. Their respective error counts were 13, 13 and three. The small unanimous group had the highest observed error rate. The most confident end of the agreement curve therefore depends on a handful of examples.

The pattern changed when we asked 4B the same question in four orders. Of 60 questions for which all four replies selected the same candidate under normalized scoring, 13 were wrong. Among the seven for which no rotation supported the original answer, five were wrong. The distinction helps explain the lower average risk for stability. It also shows why perfect consistency cannot certify a prediction.

\begin{figure}[!ht]
\centering
\begin{tikzpicture}
\begin{axis}[width=0.98\linewidth,height=4.8cm,xbar,bar width=10pt,
xmin=0,xmax=42,ytick={1,2,3,4},yticklabels={Text alone,Shuffled,Last only,Ordered},
xtick={0,10,20,30,40},xlabel={Questions out of 100},axis lines=left,axis line style={gray},
tick label style={font=\small},label style={font=\small},enlarge y limits=0.17,
nodes near coords,nodes near coords style={font=\small},xmajorgrids,grid style={black!10}]
\addplot[fill=blue!85,draw=blue] coordinates {(12,1)(34,2)(32,3)(36,4)};
\addplot[fill=orange!85,draw=orange] coordinates {(9,1)(11,2)(7,3)(11,4)};
\end{axis}
\end{tikzpicture}
\caption{Strict Qwen responses. Blue counts shared valid answers. Orange counts the subset that disagrees with the original reference. With no frames, nine of 12 shared answers missed the reference. Both models supplied a valid letter on just 23 text-only items.}
\label{fig:shared}
\end{figure}
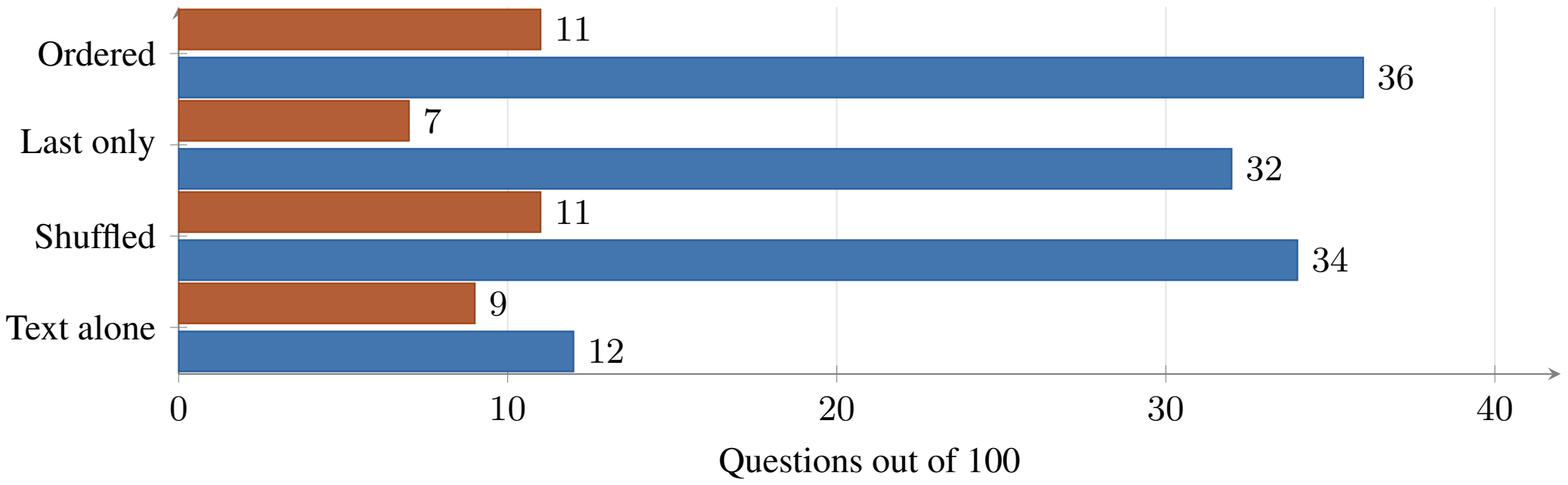

\topic{Limits of the visual evidence}
Figure~\ref{fig:shared} shows why the denominator matters when visual evidence is absent. When both models abstain, neither has committed to the same candidate. We count only matching valid letters. The small number of paired text-only replies prevents a direct comparison of the difficulty of their accepted sets.

The last sampled frame may already reveal an object's position or a collision. Conversely, a traffic light may occupy only a few pixels after resizing. A model could miss the light because of resolution, sampling, localization or interpretation. A letter alone cannot tell these failures apart. We did not independently annotate which frames establish each answer.

\topic{More calls can reinforce the original error}
We also used the rotated responses to revise the selected answer. Under normalized parsing, a rule requiring three of four 4B votes returned 76 answers. It matched 56 references, compared with 58 for the original 4B answer on those items. Requiring seven matching votes across all 12 calls returned 41 answers and matched 28 references. The original 4B answer also matched 28 on that subset. Neither voting rule increased the match count on its accepted subset.

\topic{What a coverage target leaves unspecified}
On this pilot, two policies can each answer 70 questions and still expose users to different failures. A model that always declines questions about low visibility could achieve a low average risk while offering no help in the conditions that motivated VisionGuard. An evaluation for that use would need to report coverage within hazard categories as well as the overall error rate. Our task groups describe question types and do not identify those hazards.

\section{Conclusion}
On these videos, allowing a majority to revise an answer changed the total number correct by at most one in either direction under the three parsers. For selecting answers, checking the strongest model across option orders was competitive with consulting two additional checkpoints. The costs of the two approaches differ. One model can process four choice orders without loading another checkpoint. A three-model comparison requires separate model weights, yet may still yield only two valid votes.

The next test should compare the four-call stability rule with cross-model agreement on an independently reviewed sample. We would freeze the response format, match the inference budgets and report the number of valid votes per item. A driver-facing evaluation would also need to measure missed hazards, false alerts and response deadlines.

\section*{Limitations}
The 100 videos represent a stratified pilot. We selected the 4B checkpoint after observing its performance and developed the two relaxed parsers after inspecting replies. The intervals reflect variation across videos conditional on those choices. They do not account for choosing the model, parsing rule or coverage level. The validation and test reserves remain unused.

Two checkpoints share a model family. The third often ran out of output tokens. Differences in effective participation, model size and request count prevent us from isolating the value of model diversity. We used the released references without a second human review. Even an exact match can leave the model's visual reasoning unresolved.

Our controls sample still images from a bounded window. They preserve the last frame in every visual condition. Small changes in aggregate accuracy after shuffling are compatible with several explanations, including a decisive last frame or a question answerable from static scene cues. A direct test of temporal reasoning would require examples where the same final state follows different events and the correct answer depends on their order.

\section*{Ethics statement}
Driving footage can reveal bystanders and locations. We processed the videos locally and release identifiers, response records and derived measurements without republishing the footage. The benchmark uses equal weight for each question. That treats a missed red light and a minor recognition error alike. A system that abstains may also leave a driver without an answer at a critical moment. These experiments do not establish that alerts would arrive in time or improve driving decisions.

\clearpage
\bibliographystyle{plainnat}
\bibliography{references}
\clearpage
\appendix
\section*{Appendix}
\section{Reconstructing the TreeHacks vote}\label{sec:archive}
The February 2025 prototype used a submission template with IDs 1 through 251. The question sheet covers IDs 1 through 50. All three saved files contain A for the remaining 201 rows, consistent with the notebooks' padding logic. Including those rows would raise apparent unanimity from $9/50$ (18\%) to $210/251$ (83.7\%). We excluded them before comparing predictions.

We joined \texttt{o1\_baseline.csv}, \texttt{o4\_baseline.csv} and \texttt{gemini\_pro\_2.0.csv} by ID in that order. Exactly two files agreed on 35 questions. All three differed on IDs 3, 5, 17, 20, 33 and 44. The script chose the first file in each tie. Moving a different file to the front would therefore change six answers without changing any underlying prediction.

Some notebooks used C as a fallback and assumed four choices. Question 49 has three choices and questions 36 and 38 have five. We cannot distinguish defaults from deliberate answers in the exports. The filenames alone cannot establish model versions. We recovered neither the original clips nor a verified answer key, so we kept this replay separate from ODV-Bench. We exclude the fine-tuning attempt described in the project account~\citep{project} because we lack comparable run records.

\section{Run details and checks}\label{sec:run}
\subsection{Inputs and checkpoint revisions}
The exact user template below substitutes the stripped question and the four candidate texts in displayed order. The model-specific chat template wraps this text. We did not ask for a rationale.
\begin{verbatim}
{question}
A. {choice_0}
B. {choice_1}
C. {choice_2}
D. {choice_3}
Reply with one letter or UNKNOWN if the evidence is insufficient.
\end{verbatim}
We used Qwen3-VL-2B-Instruct at revision \texttt{89644892}, Qwen3-VL-4B-Instruct at \texttt{ebb281ec} and the \href{https://huggingface.co/mlx-community/SmolVLM2-500M-Video-Instruct-mlx-8bit-skip-vision}{SmolVLM2 MLX conversion} at \texttt{30d4d6a9}. The \href{https://huggingface.co/datasets/MCG-NJU/ODV-Bench}{ODV-Bench card} lists MIT. We link to the release for media access and make no separate licensing claim for depicted people or third-party footage.

\subsection{Local inference}
We used an Apple M5 with 24 GB of unified memory, Python 3.12, MLX 0.33.0 and MLX-VLM 0.8.6. We set temperature to zero and the seed to 2025. For Qwen we applied 8-bit affine quantization in groups of 64 to the language component and retained the vision component at its original precision. We used the MLX Community 8-bit SmolVLM2 conversion with the vision component excluded from quantization~\citep{smol}.

\begin{table}[!ht]
\centering
\caption{Local Qwen inference. Call times exclude frame decoding. Peak memory is the MLX peak in decimal GB. The original-precision runs used one order and the 8-bit runs used four.}
\begin{tabular*}{\linewidth}{@{\extracolsep{\fill}}llrrrr@{}}
\toprule
Model & Precision & Calls & Median (s) & 95th percentile (s) & Peak (GB)\\
\midrule
2B & Original & 100 & 1.59 & 2.87 & 5.05\\
4B & Original & 100 & 2.60 & 3.37 & 9.87\\
2B & 8-bit & 400 & 1.33 & 1.57 & 3.51\\
4B & 8-bit & 400 & 2.55 & 3.65 & 6.06\\
\bottomrule
\end{tabular*}
\end{table}

At original precision, 2B returned 79 valid letters, 18 abstentions and three invalid replies. The corresponding counts for 4B were 89, eight and three. The models answered 31 and 65 correctly. Only 4B was correct on 38 videos and only 2B on four, a difference of 34 percentage points (95\% paired interval 23 to 45, exact McNemar $p=5.65\times10^{-8}$). Eight repeated items from an interrupted 4B run matched and were counted once. Including decoding, median times were 2.34 and 3.35 seconds.

The ensemble analysis used 1,200 ordered-image calls. The visual controls reused the original Qwen baselines and added 600 calls. All 20 repeated checks matched. The median SmolVLM2 call took 0.555 seconds. These timings describe this local setup and exclude any vehicle sensing or alert delivery.

\subsection{Tied scores and video-level uncertainty}
Consider selecting 70 answers by normalized agreement. Five videos have unanimous support and 48 have one supporting peer. Those 53 answers include 16 errors. The other 41 eligible answers contain 13 errors. Selecting 17 uniformly from those 41 yields $(16+17\cdot13/41)/70=30.6\%$ expected risk. A fixed sort by video ID could give quite a different impression of this policy.

For the notation in the main text, the lowest and highest attainable risks at a tied cutoff are
\[
 R_{\min}(k)=\frac{e+\max(0,r-(b-w))}{k},\qquad
 R_{\max}(k)=\frac{e+\min(w,r)}{k}.
\]
These extrema place all correct or all incorrect tied items first. They describe sensitivity to sorting. Sampling intervals address a separate question about variation across videos.

We drew 10,000 bootstrap samples with replacement using seed 2025, keeping all model responses, orders and conditions for a video together. We recomputed paired differences within each draw and used the 2.5th and 97.5th percentiles. Every draw had enough eligible items for the reported 70-answer comparison. For the six paired visual controls we applied Holm's correction to two-sided exact McNemar tests. Adjusted $p$-values for removing all frames were $1.05\times10^{-4}$ (2B) and $2.66\times10^{-15}$ (4B). The four other adjusted values were 1.00. The exploratory risk intervals have no multiplicity adjustment.

\topic{Reproduction}From the repository root, run \texttt{python research/verify\_paper.py} with NumPy installed to check the published aggregates and risk intervals. The \href{\repo/tree/main/research/mac/ensemble}{analysis directory} contains the parser comparisons, video-level results and risk curves. Running \texttt{python plot\_data.py} in that directory writes the figure data to standard output. The \href{\repo}{project repository} also contains the historical replay and tests. OpenAI Codex assisted with implementation, analysis and drafting.

\subsection{Performance by task}\label{sec:groups}
Across the four rotations, the larger checkpoint had more reference matches in each group. The counts pool correlated responses and should not be interpreted as independent trials.
\begin{table}[!ht]
\centering
\caption{Strict reference matches pooled over four orders per video. The last two columns use the same denominator within each row.}
\begin{tabular*}{\linewidth}{@{\extracolsep{\fill}}lrrr@{}}
\toprule
Task & Calls per model & 2B & 4B\\
\midrule
Dynamic object recognition &120&23&71\\
Traffic scene retrieval &120&30&56\\
Traffic risk analysis &160&65&119\\
\bottomrule
\end{tabular*}
\end{table}
\end{document}